\documentclass[letterpaper]{article} 
\pdfoutput=1
\usepackage{aaai2027}  
\usepackage[hyphens]{url}  
\usepackage{graphicx} 
\usepackage{natbib}  
\usepackage{caption} 
\usepackage{algorithm}
\usepackage{algorithmic}

\usepackage{newfloat}
\usepackage{listings}
\DeclareCaptionStyle{ruled}{labelfont=normalfont,labelsep=colon,strut=off} 
\floatstyle{ruled}
\newfloat{listing}{tb}{lst}{}
\floatname{listing}{Listing}

\usepackage{booktabs}
\usepackage{amsmath}
\usepackage{amssymb}

\title{Beyond Missing Information: Contamination Control and Cross-State Calibration for Missing-Modality RGB–IR Object Detection}

\author {
    Siqi Jiang\textsuperscript{\rm 1},
    Xianhui Liu\textsuperscript{\rm 2}\corresponding,
    Lingyun Hu\textsuperscript{\rm 1}
}
\affiliations {
    \textsuperscript{\rm 1}School of Computer Science and Technology, Tongji University\\
    \textsuperscript{\rm 2}College of Electronics and Information Engineering, Tongji University\\
    firstAuthor@2432013@tongji.edu.cn
}

\begin{document}

\maketitle

\begin{abstract}
RGB-infrared (RGB-IR) object detectors typically assume that both modalities remain continuously available at inference time, an assumption that is often violated in complex real-world environments. 
Beyond the inevitable loss of information, modality absence may also disrupt the internal feature processing of existing fusion architectures. Our analysis identifies two sources of degradation: zero-input-induced feature contamination and state-dependent representations that are poorly compatible with a shared detection head.
To address these issues, we propose a unified missing-modality RGB-IR detection framework comprising Modality-Aware Routing (MAR), State-conditioned Distribution Calibration (SDC), and Cross-state Semantic Constraint (CSC).
MAR prevents invalid features from entering the fused representation. SDC improves the statistical compatibility of different modality states, while CSC regularizes their cross-state semantic consistency.
We further establish a unified evaluation protocol and benchmark ten representative RGB-IR detectors under joint, RGB-only, IR-only, and mixed-state inference on LLVIP and M3FD. 
The results expose the limited robustness of existing fusion methods and demonstrate that our framework substantially improves missing-modality performance while maintaining competitive complete-modality accuracy.
\end{abstract}


\section{Introduction}
RGB-IR object detection exploits complementary appearance and thermal cues to achieve stronger performance than single-modality detection~\cite{wang2024kcdnet}. 
However, most fusion-based detectors assume that both modalities remain available at inference time. Their performance degrades substantially when sensor failure or environmental interference leaves only RGB or IR input, making robustness to modality absence an important yet insufficiently studied problem.

\begin{figure}[t]
\centerline{\includegraphics[width=1.0\linewidth]{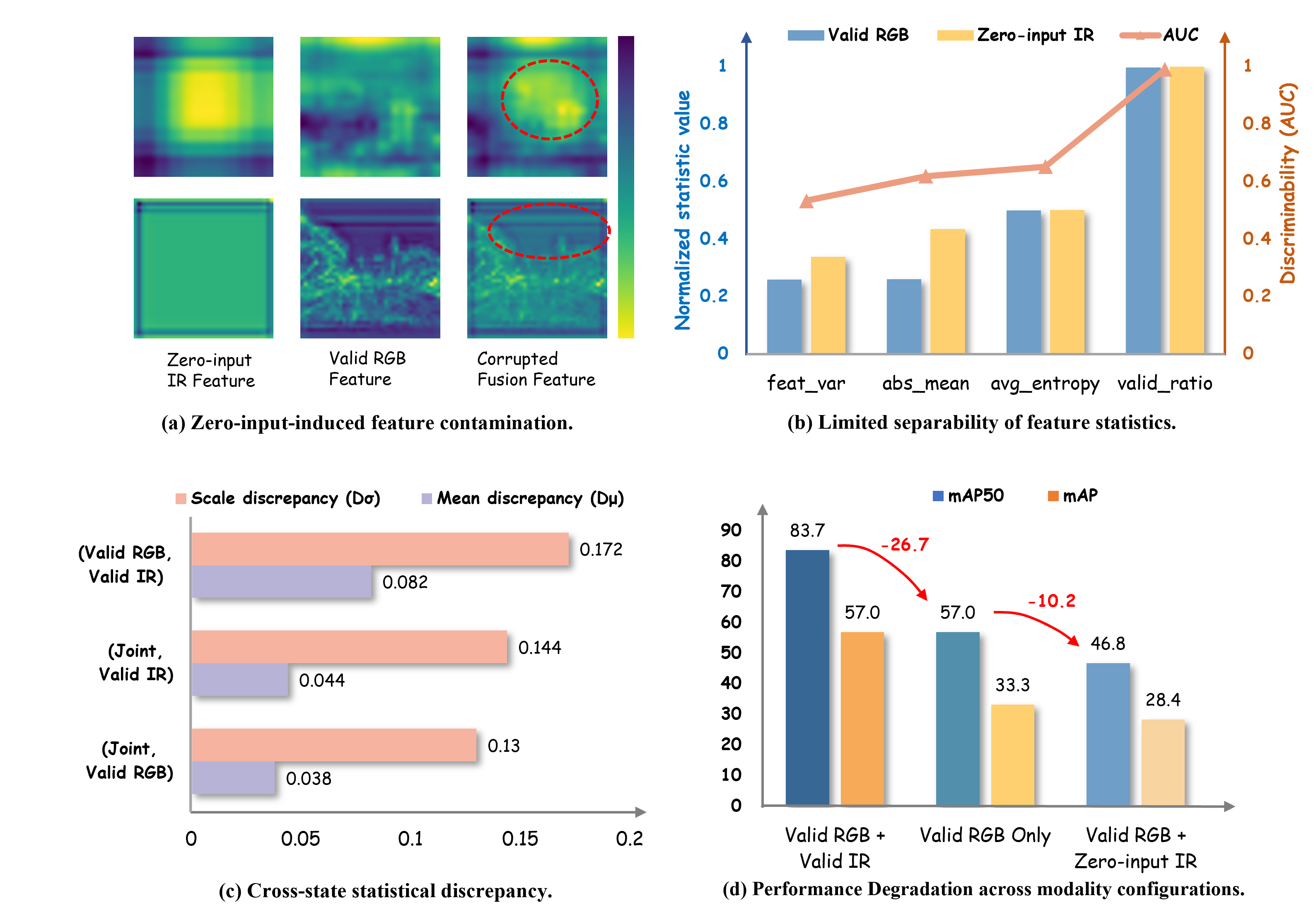}}
\caption{Empirical analysis of degradation under modality absence.
(a) All-zero inputs produce nontrivial backbone activations that contaminate the fused representation.
(b) Normalized feature statistics and their corresponding AUC scores for distinguishing valid RGB features from zero-input-induced IR features. Most statistics provide limited separability, while \textit{valid\_ratio} relies on a highly sensitive threshold.
(c) Pairwise mean and scale discrepancies among joint, valid RGB, and valid IR representations, showing that cross-state statistical mismatch remains after invalid features are excluded.
(d) Detection performance under different modality configurations on M3FD. Fusing a valid RGB feature with a zero-input-induced IR feature performs worse than using the valid RGB feature alone.}
\label{intro}
\end{figure}

Existing approaches to missing-modality inference generally follow two strategies. A simple deployment-oriented solution replaces the unavailable modality with an all-zero tensor, preserving the original input interface\cite{yang2025modality,zhang2026improved}. In contrast, learning-based approaches attempt to reconstruct the missing modality, or transfer knowledge from complete-modality representations through distillation \cite{li2026modalpatch,liu2025cross,xi2026cross}. Although reconstruction-based methods can partially compensate for lost semantic information, their performance depends on the quality of the recovered representation and does not necessarily ensure that the detector behaves consistently across different modality states.

Our empirical investigation reveals two distinct degradation mechanisms under modality absence.
\textbf{First, zero substitution causes invalid-feature contamination.}
As shown in Figure~1(a), an all-zero input still produces nontrivial backbone activations, which enter the fusion module and distort the resulting representation. Figure~1(b) further compares the normalized statistics of valid and zero-input-induced features together with their corresponding AUC scores. Although several statistics exhibit different average values, most provide only limited discriminability, making post-hoc feature-level filtering unreliable. This contamination has a direct performance cost: as shown in
Figure~1(d), fusing a valid RGB feature with a zero-input-induced IR feature reduces mAP$_{50}$ from 57.0 to 46.8 compared with using the valid RGB feature alone.
\textbf{Second, excluding invalid features does not eliminate cross-state representation mismatch.}
The joint representation is produced by multimodal fusion, whereas the valid RGB and valid IR representations are directly routed from their respective modality streams. As quantified in Figure~1(c), measurable discrepancies remain in both channel-wise means and scales across all three modality-state pairs.
These state-dependent statistics introduce an additional mismatch beyond the intrinsic information loss caused by modality absence, increasing the difficulty of processing heterogeneous representations with a shared detection head.

Motivated by these findings, we formulate missing-modality detection as a joint problem of invalid-feature contamination control and cross-state representation calibration. 
We propose a missing-modality robust RGB-IR detection framework with three complementary components. \textbf{M}odality-\textbf{A}ware \textbf{R}outing (MAR) determines modality availability before feature extraction and prevents features generated from unavailable modalities from entering fusion.
\textbf{S}tate-conditioned \textbf{D}istribution \textbf{C}alibration (SDC) reduces state-dependent statistical mismatch among joint and single-modality representations, improving their compatibility with the shared detection head. \textbf{C}ross-state \textbf{S}emantic \textbf{C}onstraint (CSC) further enforces semantic consistency among corresponding representations of the same scene across modality configurations. Together, MAR removes invalid-feature contamination, while SDC and CSC improve the statistical and semantic compatibility of different modality states.

The contributions of this work are summarized as follows:
\begin{itemize}
\item We reveal two distinct causes of degradation under modality absence: zero-input-induced feature contamination and cross-state statistical incompatibility before the shared detection head.

\item We propose a unified RGB-IR detection framework consisting of Modality-Aware Routing (MAR), State-conditioned Distribution Calibration (SDC), and Cross-state Semantic Constraint (CSC), which jointly control invalid-feature contamination and improve cross-state statistical and semantic compatibility.

\item We establish a unified missing-modality evaluation protocol and systematically benchmark ten representative RGB-IR detectors across diverse inference settings, providing a unified basis for future robustness evaluation. Our framework further achieves improvements under modality absence, where existing methods often suffer substantial degradation.
\end{itemize}

\section{Related Work}
\subsection{RGB-IR Multimodal Detection}
RGB-IR detectors typically adopt dual-stream architectures to combine the appearance details of visible imagery with the illumination-robust thermal cues of infrared imagery~\cite{zhu2025wavemamba}. Since the two modalities differ in visual characteristics, spatial registration, and feature distributions, recent studies mainly improve their interaction and alignment.

One line of research focuses on learning complementary interactions while preserving modality-specific information.
Early transformer-based methods such as CFT~\cite{qingyun2021cross} model intra- and inter-modality dependencies through global attention. 
Beyond direct interaction, CMRFusion~\cite{yang2025cmrfusion} and CDDFuse~\cite{zhao2023cddfuse} decompose multimodal representations into shared and modality-specific components, aiming to retain complementary cues while reducing redundant fusion.
Another line addresses the spatial and semantic discrepancies between RGB and IR representations. Weakly aligned fusion method~\cite{zhang2021weakly} estimates cross-modal feature offsets before aggregation, while DAMSDet~\cite{guo2024damsdet} and CF-Deformable DETR~\cite{fu2024cf} use deformable attention to adaptively establish spatial correspondence. Beyond geometric misalignment, MDACL~\cite{liu2026modality} addresses modality-dependent distribution and optimization discrepancies through hierarchical semantic guidance.

Despite their different interaction and alignment mechanisms, these methods are predominantly developed under the assumption that both RGB and IR inputs are available at inference time. When either modality is missing, this assumption no longer holds, and the resulting change in feature composition cannot be adequately accommodated by the original architecture, leading to substantial performance degradation.

\subsection{Multimodal Learning under Missing-Modality}
Multimodal learning under missing modalities aims to maintain reliable predictions when one or more input streams are unavailable at inference time.
A common strategy is to expose the model to incomplete modality combinations during training. Modality dropout randomly removes selected inputs, encouraging the network to avoid over-reliance on a particular modality and generalize across different availability states. Scarf-DETR~\cite{yang2025modality} combines pseudo-modality dropout with modality-agnostic deformable attention to support both complete and single-modality inference. 
Such methods improve robustness by augmenting the training distribution with diverse modality states.

Another line of work compensates for missing information through reconstruction, shared representation learning, or consistency regularization. IPL~\cite{lu2025modality} employs invertible prompt learning to generate content-preserving prompts for unavailable modalities from observed inputs. ShaSpec~\cite{wang2023multi} learns shared and modality-specific representations with auxiliary alignment and modality-classification objectives. Tian et al.~\cite{tian2025learning} simulate modality degradation and impose consistency between detectors receiving complete and degraded observations. These approaches primarily improve robustness by recovering missing semantics or regularizing representations across modality conditions.
Unlike reconstruction-based approaches, our method does not attempt to recover the unavailable modality. Instead, it directly regulates the representations generated under different modality states before they are processed by the shared detection head.

\begin{figure*}[t]
\centerline{\includegraphics[width=1.0\linewidth]{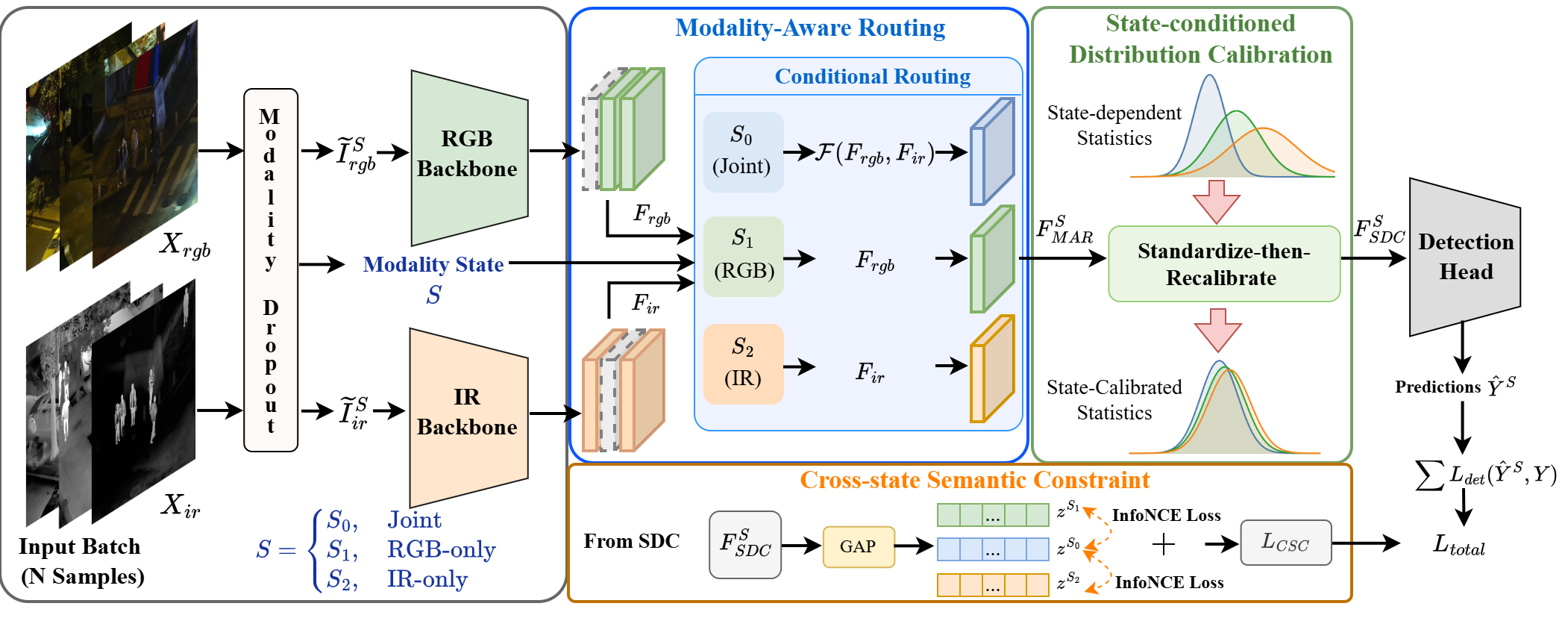}}
\caption{Overview of the proposed missing-modality robust RGB-IR detection framework.}
\label{overview}
\end{figure*}

\section{Methods}
\subsection{Problem Formulation}
Consider a standard RGB-IR object detector with a pair of images $(X_{rgb},X_{ir}) \in \mathbb{R}^ {3\times H\times W} \times \mathbb{R}^{3\times H\times W}$.
For each modality \(k\in\{rgb,ir\}\), we introduce an availability indicator \(m_k\in\{0,1\}\), where \(m_k=1\) denotes that the sensor observation is available and \(m_k=0\) denotes modality absence.
To preserve the original dual-stream input interface, an unavailable modality is encoded by an all-zero placeholder. The actual network input is therefore defined as
\begin{equation}
\widetilde I_k = m_k X_k+(1-m_k)\mathbf{0},
\end{equation}
where \(\mathbf{0}\in\mathbb{R}^{3\times H\times W}\).
Accordingly, \(\widetilde I_k=X_k\) when the modality is available and \(\widetilde I_k=\mathbf{0}\) when it is absent.

The modality availability vector \(\mathbf{m}=(m_{rgb},m_{ir})\) induces three valid inference states:
\begin{equation}
    S = \begin{cases}
        S_0 \  : \ m_{rgb} = 1 \ , \ m_{ir} = 1 \ \text{(Joint)}\\
        S_1 \ : \ m_{rgb} = 1 \ , \ m_{ir} = 0 \ \text{(RGB-only)}\\
        S_2 \ : \ m_{rgb} = 0 \ , \ m_{ir} = 1 \ \text{(IR-only)}
    \end{cases}
\end{equation}

Let \(G_{\theta}\) denote a generic RGB-IR detector parameterized by \(\theta\), which maps the input pair to a detection output:
\begin{equation}
\hat{Y}^{S} = 
G_{\theta} \left(\widetilde I_{rgb}^{S}, \widetilde I_{ir}^{S} \right), \qquad S\in\{S_0,S_1,S_2\} ,
\end{equation}
where \(\hat{Y}^{S}\) denotes the detection prediction under modality state \(S\), and \(Y\) denotes the corresponding ground-truth annotations.
A missing-modality robust detector is expected to minimize the detection loss over all valid modality states:
\begin{equation}
\min_{\theta} \sum_{S\in\{S_0,S_1,S_2\}}
\mathcal{L}_{det}\left(\hat{Y}^{S},Y\right),
\label{object}
\end{equation}
where \(\mathcal{L}_{det}\) denotes the standard object detection loss.

\subsection{Overview}
As illustrated in Figure~\ref{overview}, given a paired RGB-IR sample, a modality-dropout mechanism constructs the three modality states \(S_0\), \(S_1\), and \(S_2\) during training.
The corresponding inputs are processed by the dual-stream backbone, after which {Modality-Aware Routing (MAR)} selects either the multimodal fusion path or the available single-modality path, preventing features generated from missing-modality placeholders from entering fusion. 
The routed representation \(F_{\mathrm{MAR}}^{s}\) is then transformed by {State-conditioned Distribution Calibration (SDC)} according to its modality state before being fed into the shared detection head. 
Meanwhile, {Cross-state Semantic Constraint (CSC)} applies \(\mathcal{L}_{\mathrm{CSC}}\) to state-associated representations of the same scene, encouraging semantic consistency across modality states while preserving inter-scene discriminability. The detection and contrastive objectives are jointly optimized during training.

\subsection{Modality-Aware Routing (MAR)}
The purpose of Modality-Aware Routing (MAR) is to prevent features generated from unavailable modalities from contaminating multimodal fusion. 
For modality \(k\in\{rgb,ir\}\), the actual network input is defined as \(\widetilde I_k=m_kX_k+(1-m_k)\mathbf{0}\), where \(m_k\) indicates modality availability. Although \(\widetilde I_k=\mathbf{0}\) when \(m_k=0\), passing this placeholder through a learned encoder $E_k$ does not necessarily produce a silent feature:
\begin{equation}
F_k=E_k(\widetilde I_k), \qquad
E_k(\mathbf{0})\neq\mathbf{0}.
\end{equation}

As demonstrated in Figure~\ref{intro}, zero-input-induced features cannot be reliably distinguished from valid features in the feature space. MAR therefore uses sensor-status metadata to determine the availability vector \(\mathbf{m}=(m_{rgb},m_{ir})\) before feature extraction, which in turn specifies the current modality state \(S\).

Given the backbone features \(F_{rgb}\) and \(F_{ir}\), MAR constructs the state-dependent representation by conditionally selecting the valid processing path:
\begin{equation}
F_{\mathrm{MAR}}^{S}=
\begin{cases}
\mathcal{F}(F_{rgb},F_{ir}), & S=S_0,\\
F_{rgb}, & S=S_1,\\
F_{ir}, & S=S_2,
\end{cases}
\label{eq:mar}
\end{equation}
where \(\mathcal{F}(\cdot,\cdot)\) denotes the multimodal fusion operator. 
This routing prevents zero-input-induced features from entering the fusion stage.

Although MAR removes invalid-feature contamination, the resulting representations are still produced by heterogeneous pathways: the joint state uses multimodal fusion, whereas the single-modality states originate from the RGB and IR streams, respectively. Their feature distributions therefore remain
state-dependent before the detection head:
\begin{equation}
P(F_{\mathrm{MAR}}\mid S_i)
\not\equiv
P(F_{\mathrm{MAR}}\mid S_j),
\qquad i\neq j.
\end{equation}
This cross-state mismatch motivates SDC and CSC, which improve the statistical compatibility and semantic consistency of the routed representations, respectively.

\subsection{State-conditioned Distribution Calibration (SDC)}
Although MAR removes contamination of invalid features, its outputs are generated by heterogeneous fusion and single-modality pathways, resulting in state-dependent feature statistics. State-conditioned Distribution Calibration (SDC) therefore adopts a standardize-then-recalibrate strategy to improve the compatibility of these representations with the shared detection head.
Given the routed feature \(F_{\mathrm{MAR}}^{S}\in\mathbb{R}^{C\times h\times w}\) under modality state \(S\), SDC first applies instance normalization without affine parameters. For each channel, the standardized feature is computed as:
\begin{equation}
\widehat{F}^{S} =\frac{
F_{\mathrm{MAR}}^{S}-\mu(F_{\mathrm{MAR}}^{S})}{
\sqrt{\operatorname{Var}(F_{\mathrm{MAR}}^{S})+\epsilon}
},
\end{equation}
where \(\mu(\cdot)\) and \(\operatorname{Var}(\cdot)\) are calculated over the spatial dimensions. This operation removes sample-specific offsets and scales introduced by different representation pathways.
SDC then applies a state-conditioned affine transformation:
\begin{equation}
F_{\mathrm{SDC}}^{S}=\gamma_{S}\odot\widehat{F}^{S}+\beta_{S},
\qquad
S\in\{S_0,S_1,S_2\},
\end{equation}
where \(\gamma_{S},\beta_{S}\in\mathbb{R}^{C}\) are learnable channel-wise parameters and \(\odot\) denotes element-wise multiplication. The parameters corresponding to the current modality state are selected according to \(S\)
and optimized with the detection objective.

By separating sample-level standardization from state-specific
recalibration, SDC mitigates harmful statistical variations across modality states while retaining the flexibility required by their different semantic content.

\subsection{Cross-state Semantic Constraint (CSC)}
SDC calibrates state-dependent feature statistics but does not explicitly preserve the semantic correspondence between representations of the same scene. To complement this statistical calibration, we introduce a Cross-state Semantic Constraint (CSC) based on contrastive learning.

For a joint-modality sample, the RGB feature, IR feature, and their fused representation are simultaneously available, corresponding to the pathways used under \(S_1\), \(S_2\), and \(S_0\), respectively. Before computing CSC, each representation is calibrated by SDC using the parameters associated with its corresponding modality state, yielding three state-associated views of the same scene. Representations from the same scene are treated as positive pairs, whereas those from different scenes serve as negatives.

Given the calibrated feature \(F_{\mathrm{SDC},i}^{S}\) of the \(i\)-th joint-modality sample, we obtain its global representation as:
\begin{equation}
z_i^{S}
= \frac{ \operatorname{GAP}(F_{\mathrm{SDC},i}^{S})}{
\left\|
\operatorname{GAP}(F_{\mathrm{SDC},i}^{S})
\right\|_2},
\qquad
S\in\{S_0,S_1,S_2\},
\end{equation}
where \(\operatorname{GAP}(\cdot)\) denotes global average pooling. Taking the joint-modality representation as the anchor, the cross-state contrastive loss is defined as:
\begin{equation}
\begin{aligned}
\mathcal{L}_{\mathrm{CSC}}=-\frac{1}{2M_0}\sum_{i=1}^{M_0}
\Bigg[&\log\frac{\exp\!\left((z_i^{S_0})^{\top}z_i^{S_1}/\tau\right)}{
\sum_{j=1}^{M_0}\exp\!\left((z_i^{S_0})^{\top}z_j^{S_1}/\tau\right)}
\\
+&\log\frac{\exp\!\left((z_i^{S_0})^{\top}z_i^{S_2}/\tau\right)}{
\sum_{j=1}^{M_0}\exp\!\left((z_i^{S_0})^{\top}z_j^{S_2}/\tau\right)}\Bigg],
\end{aligned}
\label{eq:csc}
\end{equation}
where \(M_0\) is the number of joint-modality samples in the batch and \(\tau\) is the temperature parameter.
Following the InfoNCE formulation, minimizing \(\mathcal{L}_{\mathrm{CSC}}\) increases the similarity between representations of the same scene across modality states while retaining inter-scene discriminability.

\subsection{Training Strategy and Full Objective}

\textbf{Modality Dropout.}
During training, batch-level modality dropout is employed to construct the three modality states. For each mini-batch, a proportion \(p/2\) of the samples is assigned to the RGB-only state \(S_1\) by setting \(m_{ir}=\mathbf{0}\), another \(p/2\) is assigned to the IR-only state \(S_2\) by setting \(m_{rgb}=\mathbf{0}\), and the remaining \(1-p\) samples retain both modalities as \(S_0\). This strategy exposes the detector to all modality configurations and provides state-specific training samples for SDC.

\noindent\textbf{Full Objective.}
For each sample \(i\), the detection loss is computed under its assigned modality state \(S\). The CSC loss is applied only to joint-modality samples in \(S_0\). The overall training objective is:
\begin{equation}
\mathcal{L}_{\mathrm{total}} = \frac{1}{M}\sum_{i=1}^{M} \mathcal{L}_{\mathrm{det}} \left(\widehat{Y}_i^{S},Y_i\right)
+
\lambda_{\mathrm{CSC}} \mathcal{L}_{\mathrm{CSC}},
\label{eq:total_loss}
\end{equation}
where \(M\) denotes the batch size and
\(\lambda_{\mathrm{CSC}}\) balances the detection and CSC objectives.

\begin{table*}[]
\setlength{\tabcolsep}{0.8mm}
\centering
\begin{tabular}{cccccccccccccc}
\hline
\multicolumn{1}{c|}{{Method}} &  \multicolumn{2}{c|}{Joint}       & \multicolumn{2}{c|}{RGB-only}      & \multicolumn{2}{c|}{70\%RGB / 30\%IR} & \multicolumn{2}{c|}{50\%RGB / 50\%IR} & \multicolumn{2}{c|}{30\%RGB / 70\%IR} & \multicolumn{2}{c|}{IR-only}  &  \multicolumn{1}{c}{{APD ($\downarrow$)}}  \\ \cline{2-13} 
\multicolumn{1}{c|}{}     & mAP$_{50}$ & \multicolumn{1}{c|}{mAP}         & mAP$_{50}$   & \multicolumn{1}{c|}{mAP}            & mAP$_{50}$    & \multicolumn{1}{c|}{mAP}           & mAP$_{50}$    & \multicolumn{1}{c|}{mAP}   & mAP$_{50}$    & \multicolumn{1}{c|}{mAP}   & mAP$_{50}$ & \multicolumn{1}{c|}{mAP} & \multicolumn{1}{c}{} \\ \hline
ICAFusion     & 81.9  & 50.5                     & 43.3    & 20.3                     & 37.6     & 18.3                       & 38.6     & 19.0                       & 35.3     & 17.7                       & 33.5  & 17.4     & 31.96          \\
DAMSDet       & 79.6  & 52.8                     & 66.7    & 42.5                     & 58.9     & 36.8                       & 44.0     & 27.0                       & 35.5     & 21.4                       & 25.3  & 13.6     & 24.54          \\
MS2Fusion     & \textbf{{90.2}}  & \textbf{63.3}                     & \underline{75.2}    & \underline{49.1}                     & \underline{68.8}     & \underline{44.1}                       & 62.7     & \underline{39.8}                       & 59.3     & \underline{37.1}                       & 52.8  & 31.1     & 23.06          \\
ADCNet        & 80.2  & 49.5                     & 2.0e-05 & 2.8e-06                  & 22.0     & 12.8                       & 34.2     & 19.9                       & 53.9     & 31.8                       & \underline{72.2}  & \underline{43.1}     & 27.98          \\
MDACL         & 84.0  & 57.2                     & 55.9    & 32.3                     & 54.3     & 32.4                       & 51.3     & 30.9                       & 50.5     & 30.7                       & 49.9  & 30.1     & 25.92          \\
DEYOLO        & 82.6  & 54.9                     & 44.9    & 26.4                     & 39.0     & 23.9                       & 36.8     & 22.4                       & 33.9     & 21.4                       & 31.3  & 19.6     & 32.16          \\
TFDet         & 83.7  & 53.2                     & 70.0    & 42.8                     & 62.1     & 37.5                       & 56.9     & 34.7                       & 52.0     & 31.3                       & 42.7  & 25.0     & 18.94          \\
UniRGB-IR     & 59.7  & 37.7                     & 2.9     & 1.4                      & 3.9      & 2.0                        & 6.4      & 3.4                        & 7.1      & 3.7                        & 8.8   & 4.7      & 34.66          \\
RSDet         & \underline{87.8}  & 55.8                     & 71.2    & 45.2                     & 62.5     & 39.4                       & 40.2     & 24.6                       & 26.3     & 15.5                       & 13.1  & 7.0      & 29.46          \\
Scarf-DETR    & 84.9  & 53.8                     & 68.4    & 40.2                     & 67.0     & 39.4                       & \underline{64.0}     & 38.1                       & \underline{62.1}     & 37.0                       & 60.3  & 36.2     & \underline{15.62}         \\
Ours          & 84.4  & \underline{57.6}                     & \textbf{78.4}    & \textbf{50.6}                    & \textbf{77.3}     & \textbf{50.4}                       & \textbf{75.4}     & \textbf{49.3}                       & \textbf{73.7}     & \textbf{48.2}                       & \textbf{72.5}  & \textbf{47.5}     & \textbf{8.40}            \\  
\hline
\end{tabular}
\caption{Quantitative results on M3FD under various missing-modality configurations. The best results are marked in \textbf{bold}, and the second-best results are \underline{underlined}. APD (\(\downarrow\)) denotes the Average Performance Drop relative to the joint modality state. }\label{M3FD}
\end{table*}

\section{Experiments}

\subsection{Experimental Setup}
\paragraph{Missing-Modality Evaluation Protocol.}
We evaluate each detector under three atomic modality states: $S_0, S_1, S_2,$ corresponding to joint, RGB-only, and IR-only inference respectively. 
For \(S_1\) and \(S_2\), the unavailable modality is replaced with an all-zero tensor. 
In addition to the three atomic states, we construct three mixed-state test compositions:
$C_{70/30}, C_{50/50}, C_{30/70},$
where \(C_{r/i}\) denotes a test set containing \(r\%\) RGB-only samples and \(i\%\) IR-only samples. For example, under \(C_{70/30}\), \(70\%\) of the test samples are assigned to \(S_1\), while the remaining \(30\%\) are assigned to \(S_2\). These settings characterize deployment environments in which sensor availability varies across samples.

For each mixed-state composition, we generate three independent random
partitions. All compared methods are evaluated on exactly the same partitions, and the reported result is averaged over the three trials.

\paragraph{Datasets and Metrics.}
We conduct experiments on two representative RGB-IR detection datasets,
LLVIP~\cite{jia2021llvip} and M3FD~\cite{liu2022target}, using their official data splits. LLVIP mainly contains low-light pedestrian scenes, where infrared observations are typically more informative than RGB inputs. M3FD covers more diverse scenes, weather conditions, and object categories, with relatively complementary information across the two modalities. 
Detailed dataset statistics are provided in the Appendix.

We report mAP and mAP$_{50}$ under each modality configuration, where mAP is averaged over IoU thresholds from 0.50 to 0.95 and mAP$_{50}$ denotes AP at an IoU threshold of 0.50. To summarize the relative degradation caused by modality absence, we define the \textbf{Average Performance Drop (APD)}:
\begin{equation}
\operatorname{APD} = \operatorname{mAP}(S_0) - \frac{1}{5}
\sum_{\mathcal{C}\in\mathcal{C}_{\mathrm{miss}}}
\operatorname{mAP}(\mathcal{C}),
\end{equation}
where $\mathcal{C}_{\mathrm{miss}} = \{S_1,S_2,C_{70/30},C_{50/50},C_{30/70}\}.$
A lower APD indicates a smaller average performance loss relative to
joint-modality inference.

\paragraph{Compared Methods.}
We systematically evaluate ten representative RGB-IR detectors covering five technical categories: attention and interaction-based models, calibration and domain-specific models, enhancement and decoupling models, a foundation-model adapter, and a dedicated robustness framework. The compared methods include
ICAFusion~\cite{shen2024icafusion},
DAMSDet~\cite{guo2024damsdet},
MS2Fusion~\cite{shen2025multispectral},
ADCNet~\cite{he2023misaligned},
MDACL~\cite{liu2026modality},
RSDet~\cite{zhao2025removal},
DEYOLO~\cite{chen2024deyolo},
TFDet~\cite{zhang2024tfdet},
UniRGB-IR~\cite{yuan2025unirgb}, and
Scarf-DETR~\cite{yang2025modality}. Among them, Scarf-DETR is specifically
designed for missing-modality RGB-IR detection, while the remaining methods assume complete inputs in their original settings.

All compared methods are reproduced using their official open-source implementations and recommended training configurations. To ensure controlled comparison, all models use the same dataset splits and an input resolution of \(640\times640\) during both training and evaluation. Detailed information about these methods is provided in the Appendix.

\paragraph{Implementation Details.}
All experiments are implemented in PyTorch and conducted on NVIDIA RTX 4090 GPUs. For our method, optimization is performed using SGD with a momentum of 0.937 and a weight decay of \(5\times10^{-4}\). The initial learning rate is set to 0.01 and decayed using a cosine annealing schedule.
The modality-dropout ratio is set to \(p=0.3\). The loss weight is set to
\(\lambda_{\mathrm{CSC}}=0.1\). The input resolution is set to \(640\times640\).

\begin{table*}[]
\setlength{\tabcolsep}{0.8mm}
\centering
\begin{tabular}{cccccccccccccc}
\hline
\multicolumn{1}{c|}{{Method}}  & \multicolumn{2}{c|}{Joint}       & \multicolumn{2}{c|}{RGB-only}      & \multicolumn{2}{c|}{70\%RGB / 30\%IR} & \multicolumn{2}{c|}{50\%RGB / 50\%IR} & \multicolumn{2}{c|}{30\%RGB / 70\%IR} & \multicolumn{2}{c|}{IR-only}  & \multicolumn{1}{c}{APD ($\downarrow$)} \\ \cline{2-13} 
\multicolumn{1}{c|}{}     & mAP$_{50}$ & \multicolumn{1}{c|}{mAP}      & mAP$_{50}$   & \multicolumn{1}{c|}{mAP}         & mAP$_{50}$    & \multicolumn{1}{c|}{mAP}             & mAP$_{50}$    & \multicolumn{1}{c|}{mAP}   & mAP$_{50}$    & \multicolumn{1}{c|}{mAP}        & mAP$_{50}$         &  \multicolumn{1}{c|}{mAP}    & \multicolumn{1}{c}{}        \\ \hline
ICAFusion        & 96.9  & 60.8                     & 11.7    & 5.4                      & 33.9     & 19.2                       & 50.1     & 28.7         & 66.7     & 38.9            & 95.3    & 56.6    & 31.04     \\
DAMSDet          & \textbf{97.6}  & \textbf{68.0}                     & 15.7    & 5.8                      & 43.1     & 26.2                       & 60.6     & 39.6         & 74.3     & 49.9            & \textbf{97.3}    & \textbf{67.2}    & 30.26    \\
MS2Fusion        & 96.3  & 63.8                     & 4.2     & 2.1                      & 28.7     & 19.6                       & 48.4     & 33.2         & 67.4     & 46.1            & 95.8    & 64.1    & 30.78    \\
ADCNet           & 96.4  & 62.8                     & 9.6e-07 & 1.7e-07                  & 27.3     & 18.1                       & 45.3     & 29.7         & 63.8     & 41.7            & 95.3    & 61.6    & 32.58    \\
MDACL            & 95.7  & 64.0                     & 0.0     & 0.0                      & 41.6     & 28.0                       & 60.6     & 40.4         & 76.0     & 50.6            & 93.4    & 62.1    & 27.78    \\
DEYOLO           & 96.3  & 63.8                     & 0.0     & 0.0                      & 44.9     & 30.2                       & 63.6     & 42.3         & 78.6     & 52.0            & 95.6    & 63.2    & 26.26    \\
TFDet            & 96.8  & 65.2                     & 32.9    & 15.1                     & 36.7     & 25.1                       & 51.8     & 35.1         & 73.2     & 50.4            & 96.2    & 64.4    & 27.18    \\
UniRGB-IR        & 89.8  & 53.9                     & 0.0     & 0.0                      & 3.4      & 1.6                        & 9.1      & 3.0          & 11.4     & 3.8             & 16.2    & 5.3     & 51.16    \\
RSDet            & 96.0  & 61.0                     & 0.0     & 0.0                      & 12.7     & 8.0                        & 48.5     & 30.3         & 72.0     & 45.4            & 95.5    & 60.0    & 32.26    \\
Scarf-DETR       & 95.6  & 62.3                     & \underline{78.5}    & \underline{43.3}                     & \underline{80.3}     & \underline{46.7}                       & \underline{83.8}     & \underline{52.0}         & \underline{86.4}     & \underline{56.6}            & 90.3    & 59.2    & \underline{10.74}        \\ 
Ours             & \underline{97.3}  & \underline{65.7}                     & \textbf{84.8}    & \textbf{46.5}                     & \textbf{90.1}     & \textbf{54.3}                       & \textbf{92.9}     & \textbf{58.6}         & \textbf{94.7}     & \textbf{61.5}            & \underline{96.5}    & \underline{64.9}    & \textbf{8.54}   \\ \hline
\end{tabular}
\caption{Quantitative results on LLVIP under various missing-modality configurations. The best results are marked in \textbf{bold}, and the second-best results are \underline{underlined}. APD (\(\downarrow\)) denotes the Average Performance Drop relative to the joint modality state.
}\label{LLVIP}
\end{table*}

\subsection{Robustness of Existing Detectors}
Tables~\ref{M3FD} and~\ref{LLVIP} show that strong performance under complete modalities does not necessarily imply robustness to modality absence. On LLVIP, most detectors exhibit highly asymmetric degradation, with substantially larger performance drops when IR is unavailable, reflecting their dependence on the more informative infrared modality in low-light scenes. On M3FD, although RGB and IR provide more complementary information, existing methods still degrade markedly under both single-modality and mixed-state settings.

Scarf-DETR achieves lower APD than conventional fusion methods, demonstrating the benefit of explicitly training for incomplete inputs. TFDet also exhibits comparatively strong robustness despite not being designed for modality absence, suggesting that suppressing interference in fused features may partially alleviate missing-modality degradation. These observations motivate our explicit treatment of invalid-feature contamination and cross-state representation incompatibility. 
Further analyses of the degradation patterns and their causes are provided in the Appendix.

\subsection{Comparison with State-of-the-Art Methods}
Tables~\ref{M3FD} and~\ref{LLVIP} compare our framework with representative RGB-IR detectors under joint, single-modality, and mixed-state settings. Our method achieves the best or competitive performance across nearly all configurations, demonstrating a favorable balance between complete-modality accuracy and missing-modality robustness.
Under the joint state \(S_0\), our method remains competitive with interaction-based detectors such as DAMSDet. This indicates that introducing robustness-oriented components does not impair the model's ability to exploit complementary RGB and IR information. 

The advantage becomes more pronounced under modality absence. On LLVIP, our method achieves an mAP$_{50}$ of \(84.8\%\) in the RGB-only state, outperforming the dedicated robustness framework Scarf-DETR by \(6.3\) points, while several conventional fusion methods degrade severely when IR is unavailable. On M3FD, our method obtains mAP$_{50}$ scores of \(78.4\%\) and \(72.5\%\) under RGB-only and IR-only inference, respectively, compared with \(75.2\%\) and \(52.8\%\) for MS2Fusion.
Our method also achieves the lowest APD on both datasets, indicating the
smallest average degradation across missing and mixed-state configurations.
These results show that the proposed framework preserves strong
joint-modality performance while substantially improving reliability when
either sensor becomes unavailable.

\begin{figure}[t]
\centerline{\includegraphics[width=1.1\linewidth]{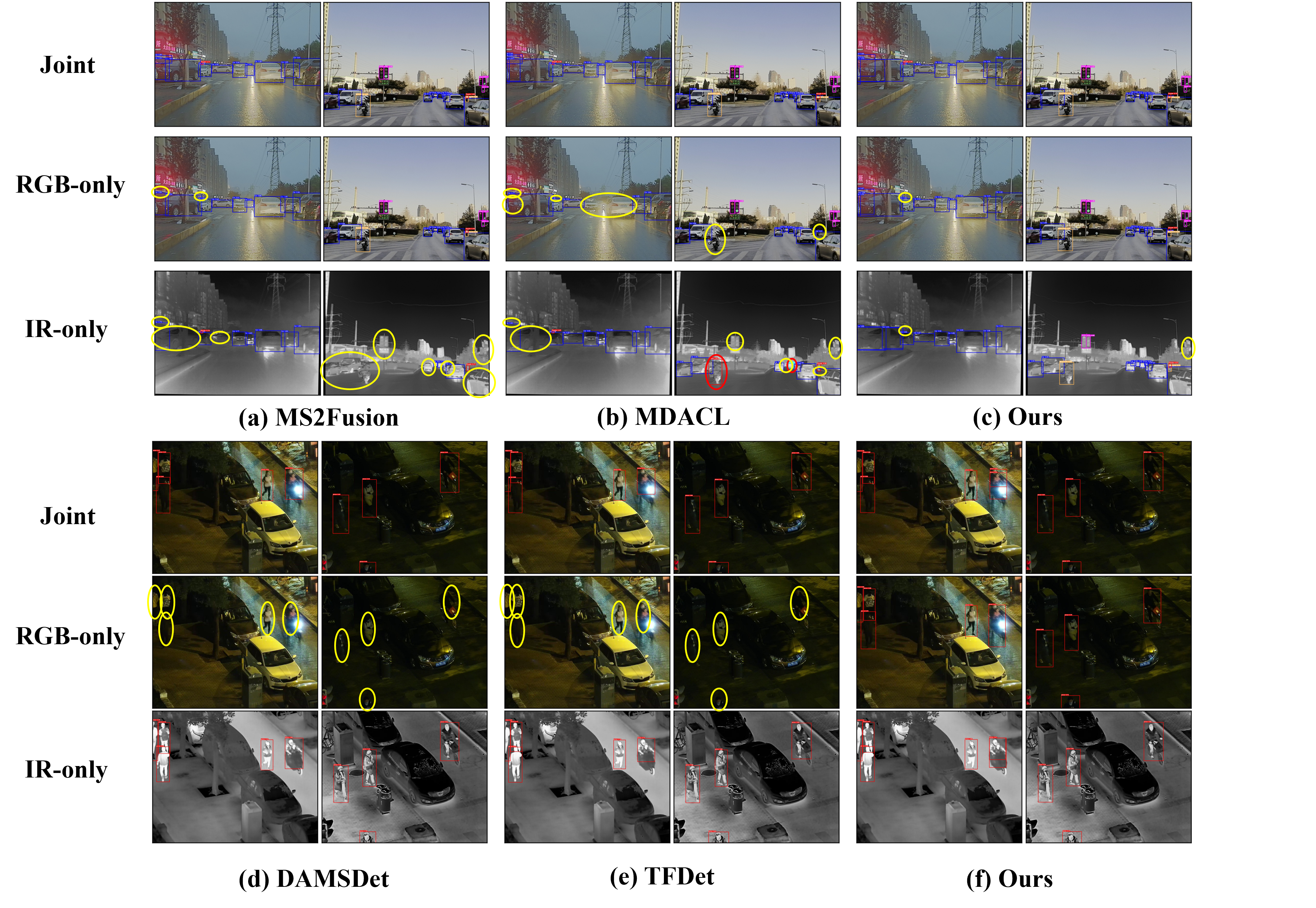}}
\caption{Qualitative results under joint, RGB-only, and IR-only settings on M3FD (a-c) and LLVIP (d-f). Yellow and red ellipses indicate missed detections and false positives relative to the joint predictions, respectively.}
\label{compare}
\end{figure}

\subsection{Qualitative Analysis}
Figure~\ref{compare} compares our method with representative detectors under joint, RGB-only, and IR-only inference. We select MS2Fusion and MDACL on M3FD, and DAMSDet and TFDet on LLVIP, covering dense outdoor scenes and challenging low-light conditions.

On M3FD, the compared methods perform reliably under joint inputs but exhibit more missed detections and false positives when only one modality is available. Their degradation is particularly evident in low-light RGB-only scenes and daytime IR-only scenes, where the remaining modality provides less discriminative information. In contrast, our method preserves most detections from the joint setting and produces more consistent predictions across the three modality states.

A similar trend is observed on LLVIP. Although DAMSDet and TFDet remain effective under IR-only inference, their performance deteriorates markedly when infrared input is unavailable. 
Our method yields predictions in the RGB-only configuration that are more consistent with those under the joint and IR-only states.
These visual comparisons further demonstrate the improved cross-state stability of the proposed framework under modality absence.

\begin{table*}[t]
\begin{center}
\begin{tabular}{cccc|cc|cc|cc|c}
\hline
         &        &     &                 &  \multicolumn{2}{c|}{Joint}          & \multicolumn{2}{c|}{RGB-only}        & \multicolumn{2}{c|}{IR-only}     \\
Dropout & MAR    & SDC & CSC  & mAP$_{50}$  & mAP    & mAP$_{50}$  & mAP     & mAP$_{50}$  & mAP     &  Parameter \\ \hline
  &          &                 &                                      & 83.7                        & 57.0                        & 46.8 & 28.4 & 35.6 & 22.4 & 37.75M\\
\multicolumn{1}{c}{$\checkmark$}  &                                  &                                  &                                      & 82.5   & 56.1   & 65.7   & 42.7  & 58.9  & 39.4   & 37.75M\\
 & \multicolumn{1}{c}{$\checkmark$} &                                  &                                      & 83.7   & 57.0 & 57.0  & 33.3   & 46.3  & 28.1 &  37.80M\\
 \multicolumn{1}{c}{$\checkmark$}  & \multicolumn{1}{c}{$\checkmark$} &                                  &                                      & 81.4  & 52.4  & 72.1   & 45.6 & 67.8  & 43.7   & 37.80M \\ \multicolumn{1}{c}{$\checkmark$}  & \multicolumn{1}{c}{$\checkmark$} & \multicolumn{1}{c}{$\checkmark$} &                                      & 83.1  & 56.1   & 75.8  & 48.7   & 71.3  & 46.1  & 38.06M  \\
 & \multicolumn{1}{c}{$\checkmark$} &    \multicolumn{1}{c}{$\checkmark$}          &     \multicolumn{1}{c|}{$\checkmark$}       & \textbf{85.4}  & \textbf{58.5}  & 65.2 & 43.2  & 60.1  &38.6 & 38.06M \\
 \multicolumn{1}{c}{$\checkmark$}  & \multicolumn{1}{c}{$\checkmark$} & \multicolumn{1}{c}{$\checkmark$} & \multicolumn{1}{c|}{$\checkmark$}    &  {84.4}  & {57.6}  & \textbf{78.4} & \textbf{50.6} & \textbf{72.5}  & \textbf{47.5}  & 38.06M \\ \hline
\end{tabular}
\end{center}
\caption{Ablation study with configurations on M3FD. The best results are highlighted in \textbf{bold}.}\label{ablation}
\end{table*}

\begin{table}[t]
\centering
\setlength{\tabcolsep}{6pt}
\begin{tabular}{lccc}
\hline
Metric & w/o SDC & w/ SDC & Relative change \\
\hline
Class Cons. $\uparrow$
& 0.9354 & \textbf{0.9536} & +1.95\% \\
Box IoU $\uparrow$
& 0.8243 & \textbf{0.8506} & +3.19\% \\
Center Dist. $\downarrow$
& 3.7362 & \textbf{3.6048} & -3.52\% \\
Size Diff. $\downarrow$
& 6.8999 & \textbf{6.6938} & -2.99\% \\
Reg. Dist. $\downarrow$
& 7.5359 & \textbf{7.2902} & -3.26\% \\
\hline
\end{tabular}
\caption{Effect of SDC on cross-state prediction consistency. Both variants use the same modality-dropout and MAR settings, differing only in whether SDC is enabled.}\label{tab:sdc_consistency}
\end{table}

\begin{table}[]
\renewcommand{\arraystretch}{1.0}
\centering
\begin{tabular}{ccccccc}
\hline
\multicolumn{1}{p{0.4cm}|}{Ratio} &  \multicolumn{2}{c|}{Joint}   & \multicolumn{2}{c|}{RGB-only}  & \multicolumn{2}{c}{IR-only}   \\ 
\multicolumn{1}{p{0.4cm}|}{}   & mAP$_{50}$ & \multicolumn{1}{p{0.4cm}|}{mAP}  & mAP$_{50}$   & \multicolumn{1}{p{0.4cm}|}{mAP}  & mAP$_{50}$    & \multicolumn{1}{p{0.4cm}}{mAP} \\ \hline
0\%         & 85.4  & 58.5     & 65.2    & 43.2        & 60.1     & 38.6        \\
10\%        & 85.1  & 58.5     & 76.5    & 49.1        & 70.1     & 45.8        \\
20\%        & 84.6  & 57.9     & 77.4    & 50.1        & 71.7     & 46.8        \\
30\%  & 84.4 & 57.6 & 78.4 & 50.6 & 72.5 & 47.5  \\
40\%        & 84.1  & 56.8     & 77.6    & 50.5        & 72.8     & 47.6         \\
80\%        & 80.2  & 53.2     & 69.7    & 44.6        & 69.1     & 44.0        \\
\hline
\end{tabular}
\caption{Sensitivity analysis of the modality dropout ratio on M3FD under joint, RGB-only, and IR-only settings.}\label{dropout}
\end{table}

\subsection{Ablation Study}
\paragraph{Core Components.}
Table~\ref{ablation} evaluates the contribution and compatibility of each component on M3FD. The baseline degrades sharply under modality absence, while introducing modality dropout substantially improves RGB-only and IR-only mAP$_{50}$ by 18.9 and 23.3 points, respectively, confirming the importance of exposing the detector to incomplete inputs during training.
MAR further improves both single-modality states when combined with modality dropout.

SDC provides consistent gains on top of dropout and MAR, increasing mAP$_{50}$ from \(72.1\%\) to \(75.8\%\) under RGB-only input and from \(67.8\%\) to \(71.3\%\) under IR-only input. 
Adding CSC further raises these scores to \(78.4\%\) and \(72.5\%\), while also recovering joint-state performance from \(83.1\%\) to \(84.4\%\). 
These results show that SDC and CSC are compatible with the routing and dropout strategy rather than improving robustness at the expense of complete-modality accuracy.
The full model achieves the best single-modality performance and the strongest overall balance across the three states, with only \(0.31\)M additional parameters.

\paragraph{Effect of SDC.}
Table~\ref{tab:sdc_consistency} evaluates cross-state prediction consistency with and without SDC. 
All metrics are computed on the common set of object instances matched under both variants and across the three state pairs $(S_0, S_1)$, $(S_0,S_2)$, and $(S_1,S_2)$.
SDC improves the class consistency rate from \(0.9354\) to \(0.9536\) and increases the cross-state box IoU from \(0.8243\) to \(0.8506\). Meanwhile, the center, size, and regression discrepancies decrease by \(3.52\%\), \(2.99\%\), and \(3.26\%\), respectively. These consistent improvements indicate that SDC makes the state-dependent representations more compatible with the shared detection head.
Further analyses in the Appendix compare SDC with standard instance
normalization and present the feature statistics across the joint, RGB-only, and IR-only states after calibration.

\paragraph{Sensitivity Analysis.}
Table~\ref{dropout} studies the modality dropout ratio on M3FD. Increasing the ratio from \(0\%\) to \(30\%\) substantially improves RGB-only and IR-only mAP$_{50}$ by 13.2 and 12.4 points, respectively, with only a 1.0-point decrease under joint inputs. Larger ratios yield little additional single-modality benefit while progressively reducing joint and RGB-only performance. We therefore set the dropout ratio to \(30\%\) as the best overall trade-off across the three modality states.

\section{Conclusion}
This work investigates the robustness of RGB-IR object detection under modality absence. Rather than viewing missing modalities solely as a loss of information, we identify two additional sources of degradation: zero-input-induced feature contamination and state-dependent representations that are insufficiently compatible with a shared detection head. Based on this diagnosis, we propose a unified framework comprising Modality-Aware Routing, State-conditioned Distribution Calibration, and Cross-state Semantic Constraint, which jointly control invalid-feature propagation and improve the statistical and semantic compatibility of different modality states.
We further provide a systematic evaluation of representative RGB-IR detectors across diverse missing-modality inference settings. The results reveal that strong complete-modality performance does not necessarily imply robustness to modality absence, while the proposed framework substantially improves missing-modality
performance and maintains competitive complete-modality accuracy.
These findings suggest that reliable multimodal perception under modality absence requires not only coping with the inevitable loss of information, but also mitigating the representation mismatch induced by different modality states.
We hope this perspective encourages the development of multimodal systems that remain dependable under dynamic and imperfect sensing conditions.

\bibliography{aaai2027}

\end{document}